\pdfoutput=1
\documentclass[letterpaper,10pt,journal,twoside]{IEEEtran}

\usepackage[utf8]{inputenc}
\usepackage[T1]{fontenc}
\usepackage{amsmath,amssymb,amsfonts}
\usepackage{graphicx}
\usepackage[caption=false,font=footnotesize]{subfig}
\usepackage{booktabs}
\usepackage{multirow}
\usepackage{makecell}
\usepackage{array}
\usepackage{xcolor}
\usepackage{listings}
\usepackage{algorithm}
\usepackage[noend]{algpseudocode}
\usepackage{stfloats}
\usepackage{tikz}
\usetikzlibrary{arrows.meta,positioning,fit,backgrounds,calc}
\usepackage{url}
\usepackage[hidelinks]{hyperref}
\usepackage[capitalise,nameinlink]{cleveref}

\graphicspath{{figure/}}

\newcommand{\rogeta}{RoGeTA}

\lstdefinestyle{prompt}{
  basicstyle=\ttfamily\scriptsize,
  breaklines=true,
  breakatwhitespace=true,
  columns=fullflexible,
  frame=single,
  framerule=0.4pt,
  rulecolor=\color{black!40},
  backgroundcolor=\color{black!3},
  xleftmargin=0pt,
  xrightmargin=0pt,
  framesep=2pt,
  showstringspaces=false,
  keepspaces=true,
}

\begin{document}

\title{\rogeta{}: A Hierarchical Real-to-Sim-to-Real\\Agentic AI Framework for\\General-Purpose Robotic Tasks}

\author{%
  Dooyeol~Koh,
  Yeong~Sang~Park,
  Jieyeon~Woo,
  Yerin~Kim,
  Sungho~Jung,\\
  Chang-Hyun~Kim,
  Byungtae~Ahn,
  Jae-Won~Im, and
  Jeong-Jung~Kim$^{\dagger}$\\[4pt]
  {\normalsize Department of AI Machinery, Research Institute of AI Robotics,}\\
  {\normalsize Korea Institute of Machinery and Materials (KIMM), Daejeon, Republic of Korea}%
  \thanks{$^{\dagger}$Project Lead and Corresponding Author (e-mail: rightcore@kimm.re.kr).}%
}

\markboth{Technical Paper}%
{Koh \MakeLowercase{\textit{et al.}}: \rogeta{}: A Hierarchical Real-to-Sim-to-Real Agentic AI Framework for General-Purpose Robotic Tasks}

\maketitle

% =====================================================================
\begin{abstract}
Deploying general-purpose service robots in everyday environments
requires solving diverse, long-horizon tasks reliably with practical
amounts of demonstration data. Monolithic end-to-end policies struggle
with long-horizon compounding errors, whereas purely symbolic pipelines
lack perceptual and execution adaptability. We present \rogeta{} (Robot
General Task AI), a hierarchical Real-to-Sim-to-Real agentic AI
framework that integrates task data acquisition, physics-based scene
virtualization, and physically grounded execution. Rather than relying
on a single end-to-end policy for every decision, \rogeta{} combines
large language and vision--language models (LLMs/VLMs) for high-level
recognition, planning, and monitoring with a hybrid primitive skill
library integrating conventional robotics (navigation, kinematics,
motion planning) and learned vision--language--action, imitation, and
reinforcement learning (VLA/IL/RL) policies, guarded by an agentic
physical harness. Three core
modules---\emph{Task Extraction}, \emph{Scene Virtualization}, and
\emph{Task Execution}---form a closed loop connecting a full-scale daily
Living Lab with articulated, domain-randomized digital twins. In
simulated mobile manipulation evaluations, hierarchical decomposition
substantially outperforms end-to-end visuomotor policies in both
reliability and execution efficiency, enabling even compact learned
skills to succeed consistently. On a physical mobile bimanual
manipulator in the Living Lab, the integrated system achieves over 90\%
success across table clearing and multi-stage long-horizon recycling and
fetch-and-deliver tasks.
\end{abstract}


% =====================================================================
\section{Introduction}
\label{sec:introduction}
% =====================================================================

\IEEEPARstart{E}{veryday} service tasks---such as clearing tables,
sorting recyclables, tidying rooms, and fetching objects across living
spaces---take place in unstructured indoor environments with changing
layouts, varied object geometries, long execution horizons, and
natural-language instructions. Unlike single-purpose automation
designed around fixed object poses and scripted trajectories,
general-purpose robotic task intelligence must interpret open-ended user
requests and execute diverse manipulation and mobility behaviors
reliably in real daily and workplace settings.

\subsection{State of the Art and Technical Bottlenecks}

Recent vision--language--action (VLA) models trained on large
multi-robot datasets---including RT-2~\cite{brohan2023rt2},
OpenVLA~\cite{kim2024openvla}, $\pi_0$~\cite{black2024pi0},
$\pi_{0.5}$~\cite{black2025pi05}, and GR00T~N1~\cite{bjorck2025gr00t}---%
map visual observations and language instructions directly to motor
actions, while multimodal embodied reasoning models such as Gemini
Robotics~\cite{gemini2025robotics} bring broad spatial and temporal
understanding to robotic control. Despite rapid progress, deploying
such models reliably on room-scale, long-horizon everyday tasks remains
challenging due to two coupled limitations:

\begin{enumerate}
  \item \emph{Limited availability of target-environment data.} Although
  public robot manipulation datasets have
  expanded~\cite{walke2023bridgedata,oxe2024,khazatsky2024droid},
  real-robot data collection remains slow and resource-intensive, and
  demonstrations captured in the actual target deployment
  environment---which most strongly govern field reliability---are
  rarely available at scale.
  \item \emph{Lack of verifiable control in monolithic end-to-end
  policies.} Monolithic policies conflate global navigation, symbolic
  task logic, and fine-grained manipulation within a single network,
  causing compounding drift over extended horizons while offering few
  mechanisms for pre-execution verification or run-time recovery.
  Meanwhile, depending solely on external AI services can introduce
  communication constraints, response delays, and data-security concerns
  in real deployments.
\end{enumerate}

\begin{figure*}[t]
  \centering
  \includegraphics[width=\textwidth]{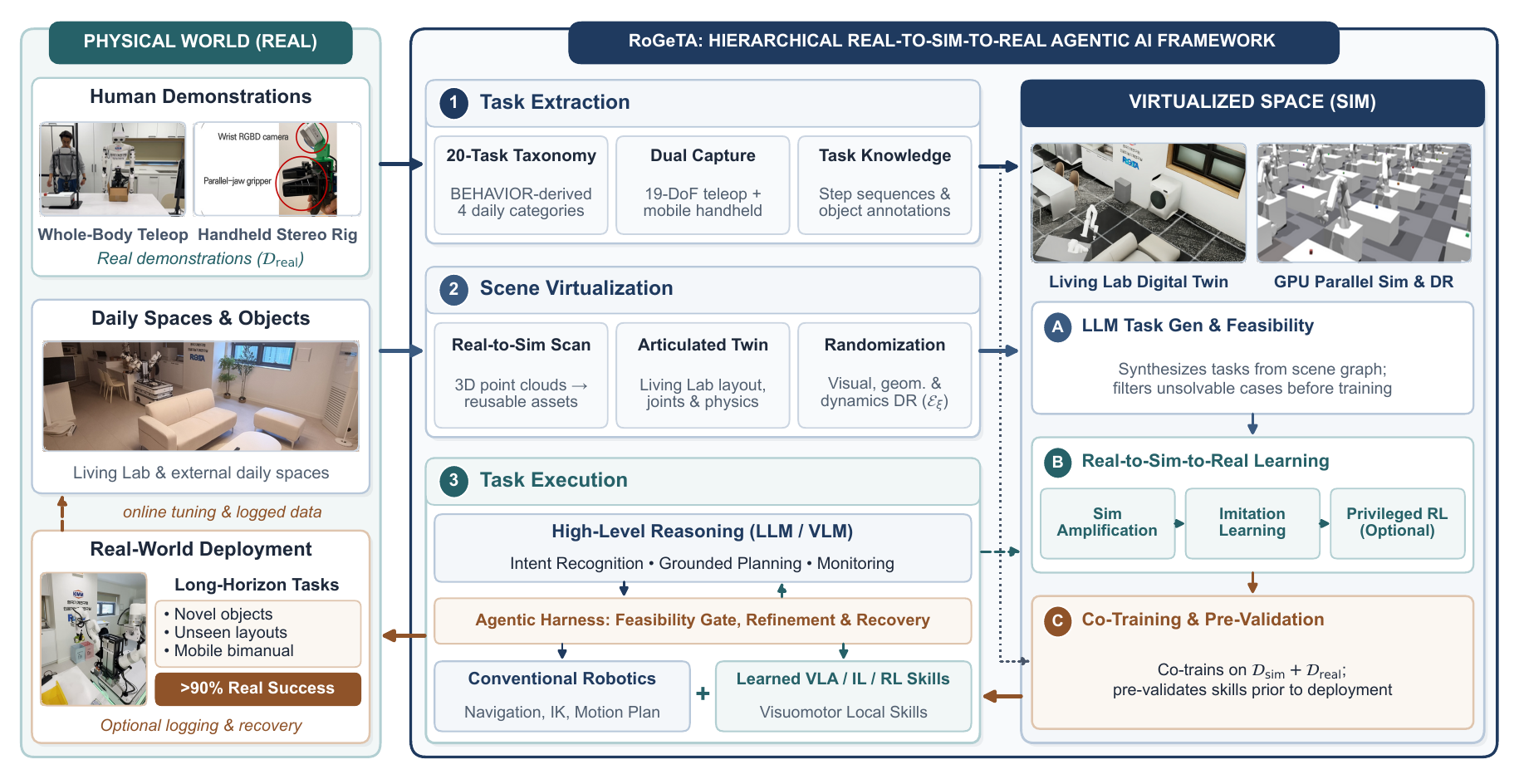}
  \caption{Overview of the \rogeta{} hierarchical Real-to-Sim-to-Real
  agentic AI framework. Human demonstrations ($\mathcal{D}_{\text{real}}$)
  and real daily spaces feed \emph{Task Extraction} and \emph{Scene
  Virtualization}, populating a physics-enabled virtualized space for
  LLM-guided task synthesis, pre-execution feasibility filtering, and
  Real-to-Sim-to-Real skill learning. Validated learned skills join
  conventional robotic routines in the hybrid skill library
  $\mathcal{S}$ and are orchestrated by \emph{Task Execution} (LLM/VLM
  reasoning and agentic physical harness) during physical deployment.}
  \label{fig:overview}
\end{figure*}

\subsection{The RoGeTA Approach and Contributions}

To address both limitations, we introduce \rogeta{} (Robot General Task
AI), a hierarchical Real-to-Sim-to-Real agentic AI framework
(\cref{fig:overview}). \rogeta{} adopts a \emph{hybrid hierarchical
architecture}: high-level recognition, task decomposition, and visual
monitoring are performed by an \textbf{LLM/VLM}, while low-level
execution dispatches a \textbf{hybrid primitive skill library} combining
established conventional robotic techniques (map-based navigation,
inverse kinematics, motion planning) with learned VLA, imitation
learning (IL), and reinforcement learning (RL) skills for visually
adaptive manipulation. A centralized \textbf{agentic physical harness} checks
kinematic and workspace feasibility prior to execution and coordinates
closed-loop recovery.

Three core modules---Task Extraction, Scene Virtualization, and Task
Execution---connect a full-scale daily Living Lab with its articulated
digital twin. Our main contributions are:
\begin{enumerate}
  \item \emph{Hybrid hierarchical agentic framework}
  (\cref{sec:framework}): a unified architecture integrating LLM/VLM
  planning, embodiment-aware and knowledge-accumulating memory, an
  agentic physical harness, and a hybrid conventional-plus-learned skill
  library.
  \item \emph{Corresponding real-and-virtual infrastructure}
  (\cref{sec:framework}): a BEHAVIOR-derived 20-task taxonomy, a
  full-scale daily Living Lab, whole-body teleoperation and custom
  mobile stereo handheld capture devices, and articulated digital twins
  supporting LLM-guided task synthesis and feasibility filtering.
  \item \emph{Staged Real-to-Sim-to-Real skill learning}
  (\cref{sec:framework:skill}): a modular pipeline progressing from
  simulation amplification and imitation learning to optional privileged
  RL, sim-and-real co-training, and online fine-tuning.
  \item \emph{Simulation and real-world validation}
  (\cref{sec:experiments}): a controlled mobile-manipulation study
  demonstrating the clear advantage of hierarchical decomposition over
  end-to-end policies, together with physical Living Lab deployments on
  multi-stage long-horizon daily tasks.
\end{enumerate}

The remainder of this paper is organized as follows. \Cref{sec:related}
reviews related work. \Cref{sec:framework} details the \rogeta{}
framework, including data acquisition, scene virtualization, skill
learning, and hierarchical agentic execution. \Cref{sec:experiments}
presents the implementation and experimental validation.
\Cref{sec:discussion} discusses insights, limitations, and future work,
and \cref{sec:conclusion} concludes the paper.

% =====================================================================
\section{Related Work}
\label{sec:related}
% =====================================================================

This section reviews five research areas underlying \rogeta{} and
identifies the remaining system-level limitations.

\subsection{Everyday-Task Benchmarks and Real-Robot Datasets}

Simulation benchmarks such as BEHAVIOR~\cite{srivastava2022behavior},
BEHAVIOR-1K~\cite{li2023behavior1k}, AI2-THOR~\cite{kolve2017ai2thor},
Habitat~2.0~\cite{szot2021habitat2}, and
RoboCasa~\cite{nasiriany2024robocasa} define structured household
activities, while physical datasets including
BridgeData~V2~\cite{walke2023bridgedata},
DROID~\cite{khazatsky2024droid}, and Open
X-Embodiment~\cite{oxe2024} aggregated demonstrations across diverse
robots and scenes. However, simulated suites seldom match a robot's
physical deployment layout, and public real-world datasets rarely cover
the specific appliances and room geometry of a target environment.
\rogeta{} adopts a BEHAVIOR-derived task taxonomy and bridges
real-world demonstrations with corresponding virtualized deployment
environments.

\subsection{Human Demonstration Interfaces}

Low-cost teleoperation systems such as ALOHA~\cite{zhao2023aloha},
GELLO~\cite{wu2024gello}, Mobile ALOHA~\cite{fu2024mobilealoha}, and
VR-based Open-TeleVision~\cite{cheng2024opentelevision} record
embodiment-aligned demonstrations, whereas robot-free handheld
interfaces such as UMI~\cite{chi2024umi} preserve natural human
dexterity through wrist-mounted sensing. Because different tasks favor
different capture regimes, \rogeta{} combines a 19-DoF whole-body VR
teleoperation rig with a custom mobile stereo handheld capture device
inspired by UMI.

\subsection{Digital Twins and Real-to-Sim-to-Real Transfer}

GPU-accelerated simulation frameworks such as Isaac
Lab~\cite{mittal2025isaaclab} and MuJoCo Warp
(\texttt{mjwarp})~\cite{mjwarp2025} enable high-throughput parallel
rollouts for domain randomization~\cite{tobin2017domain,peng2018sim2real},
privileged actor--critic or teacher--student
RL~\cite{pinto2018asymmetric,chen2020learning,lee2020learning}, and
automated demonstration amplification
(MimicGen~\cite{mandlekar2023mimicgen},
DexMimicGen~\cite{jiang2025dexmimicgen}). Recent Real-to-Sim-to-Real
approaches reconstruct physical scenes as digital twins or digital
cousins~\cite{torne2024rialto,dai2024acdc} and leverage sim-and-real
co-training~\cite{maddukuri2025cotraining} or human-in-the-loop online
RL~\cite{luo2024hilserl}. Extending beyond isolated table-top setups,
\rogeta{} virtualizes full daily spaces with articulated furniture and
incorporates LLM-guided task synthesis and feasibility filtering into
the simulation workflow.

\subsection{Action-Chunking and Generalist Policies}

Visuomotor policy learning has evolved from action-chunking and
generative action heads---ACT~\cite{zhao2023aloha}, Diffusion
Policy~\cite{chi2023diffusion}, Flow Matching~\cite{lipman2023flow}, and
Diffusion Transformers (DiT)~\cite{peebles2023dit}---to large VLA
models including RT-1~\cite{brohan2023rt1}, RT-2~\cite{brohan2023rt2},
OpenVLA~\cite{kim2024openvla}, $\pi_0$~\cite{black2024pi0},
$\pi_{0.5}$~\cite{black2025pi05}, and GR00T~N1~\cite{bjorck2025gr00t},
alongside multimodal embodied reasoning models such as Gemini
Robotics~\cite{gemini2025robotics}. Training monolithic end-to-end
policies for room-scale mobile manipulation remains data-intensive and
produces hard-to-diagnose failures. As shown in
\cref{sec:experiments:sim}, deploying learned visuomotor policies as
modular local skills within a hierarchical framework substantially
improves execution reliability and efficiency even with compact policy
architectures.

\subsection{Agentic Planning and Harnesses for Robotic Manipulation}

Language-model planners established affordance
grounding~\cite{ahn2022saycan}, executable policy
code~\cite{liang2023cap,singh2023progprompt}, composable 3D value
maps~\cite{huang2023voxposer}, and closed-loop environment
feedback~\cite{huang2022innermonologue,yao2023react}. More recent
agentic robotics studies emphasize system-level orchestration and
execution harnesses: Real2Worlds2Real~\cite{gu2026real2worlds2real}
applies agentic tool orchestration to Real-to-Sim-to-Real simulation
construction and policy synthesis, while Lai~\emph{et
al.}~\cite{lai2026agenticrobotics} analyze harness architectures
mediating VLMs and low-level robotic policies. \rogeta{} advances this
direction for real daily mobile manipulation by unifying LLM/VLM
planning, embodiment- and knowledge-aware memory, hybrid
conventional-and-learned skills, multi-modal monitoring, and a physical
feasibility harness.

% =====================================================================
\section{The \rogeta{} Framework}
\label{sec:framework}
% =====================================================================

This section presents the \rogeta{} architecture, covering its system
formulation, data acquisition, scene virtualization, Real-to-Sim-to-Real
skill learning, and hierarchical agentic execution with a physical
harness.

\subsection{System Formulation and Design Principles}
\label{sec:framework:principles}

We formulate general-purpose service execution as a hierarchical agentic
system $\Pi = (\pi_{\text{high}}, \mathcal{H}, \mathcal{S})$ operating
in a physical environment $\mathcal{E}_{\text{real}}$ paired with a
parameterized digital-twin family $\{\mathcal{E}_\xi\}_{\xi \sim p(\xi)}$.
Here, $\mathcal{S}$ denotes the \emph{hybrid primitive skill library},
\begin{equation}
  \mathcal{S} = \mathcal{S}_{\text{conv}} \cup \mathcal{S}_{\text{learn}},
  \label{eq:hybrid_lib}
\end{equation}
combining analytical conventional robotics routines
($\mathcal{S}_{\text{conv}}$: map-based navigation, inverse kinematics,
and collision-free motion planning) with learned visuomotor policies
($\mathcal{S}_{\text{learn}}$). Given a natural-language command $c$,
semantic map $M$, and runtime memory $\mathcal{K}$, the high-level
LLM/VLM planner $\pi_{\text{high}}$ generates a candidate skill
sequence $P = \{(s_i, \phi_i)\}_{i=1}^{L}$ over $\mathcal{S}$. Before
actuation, the \emph{physical harness operator}
$\mathcal{H}(P, q_t, M) \rightarrow \tilde{P} \cup \{\texttt{CANNOT\_EXECUTE}\}$
checks $P$ against the robot's physical state $q_t$, kinematic
workspace, gripper aperture, and map $M$, either rejecting infeasible
requests or refining $P$ into an executable plan $\tilde{P}$.

Four design principles guide \rogeta{} (\cref{fig:overview}):
\begin{itemize}
  \item \emph{Hybrid hierarchical decomposition}: Separating high-level
  LLM/VLM recognition and planning from low-level skill execution
  combines broad semantic reasoning with reliable conventional robotics
  and targeted VLA/IL/RL control.
  \item \emph{Explicit skill composition}: Decoupling transferable task
  logic (\emph{what}) from reusable motor skills (\emph{how}) enables
  new long-horizon tasks via planning without end-to-end retraining.
  \item \emph{Target-environment grounding}: Using the deployment
  environment both for demonstration collection (Task Extraction) and
  digital-twin reconstruction (Scene Virtualization) narrows the
  sim-to-real gap.
  \item \emph{Real-to-Sim-to-Real data efficiency}: Seed real
  demonstrations $\mathcal{D}_{\text{real}}$ are amplified in matched
  digital twins into $\mathcal{D}_{\text{sim}}$ and combined with
  real-world experience to train reusable skills.
\end{itemize}

\begin{figure*}[t]
  \centering
  \includegraphics[width=0.96\textwidth]{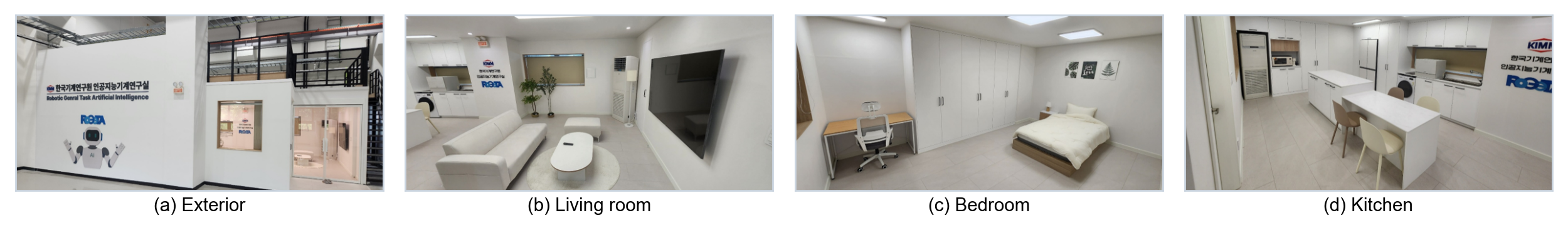}
  \caption{The RoGeTA Living Lab, a full-scale daily testbed for
  demonstration capture and physical deployment: (a)~exterior,
  (b)~living room, (c)~bedroom, and (d)~kitchen.}
  \label{fig:livinglab}
\end{figure*}

\subsection{Task Extraction and the RoGeTA Living Lab}
\label{sec:framework:extraction}

\textbf{Task taxonomy.} We derive a 20-task taxonomy from
BEHAVIOR~\cite{srivastava2022behavior} and
BEHAVIOR-1K~\cite{li2023behavior1k} by scoring daily activities on
manipulation complexity (object geometry, bimanual coordination,
precision, horizon), service relevance, and hardware feasibility. The
selected tasks span four categories---\emph{tidying}, \emph{cleaning},
\emph{cooking}, and \emph{miscellaneous} (\cref{tab:tasks})---guiding
demonstration collection, virtualization, and evaluation.

\begin{table}[t]
  \centering
  \caption{Task categories of the \rogeta{} 20-task taxonomy and
  representative daily tasks.}
  \label{tab:tasks}
  \footnotesize
  \begin{tabular}{@{}p{0.21\columnwidth}p{0.71\columnwidth}@{}}
    \toprule
    Category & Representative tasks \\
    \midrule
    Tidying        & Tidying toys; collecting laundry; making a bed;
                     putting items into a basket \\
    Cleaning       & Clearing a table; wiping a table; sorting
                     recyclables \\
    Cooking        & Setting a table; preparing groceries; pouring
                     between cups \\
    Miscellaneous  & Fetching and delivering objects; handing over items;
                     opening boxes and double doors; operating appliances \\
    \bottomrule
  \end{tabular}
\end{table}

\textbf{RoGeTA Living Lab.} Table-top benches omit inter-room mobility,
furniture clearances, and everyday lighting. We therefore built the
\emph{RoGeTA Living Lab}, a full-scale 88\,m$^2$ daily testbed
comprising a living room, bedroom, and kitchen with standard household
appliances (\cref{fig:livinglab}). Paired with its articulated digital
twin, the Living Lab enables corresponding validation across simulation
and reality.

\begin{figure}[t]
  \centering
  \includegraphics[width=0.95\columnwidth]{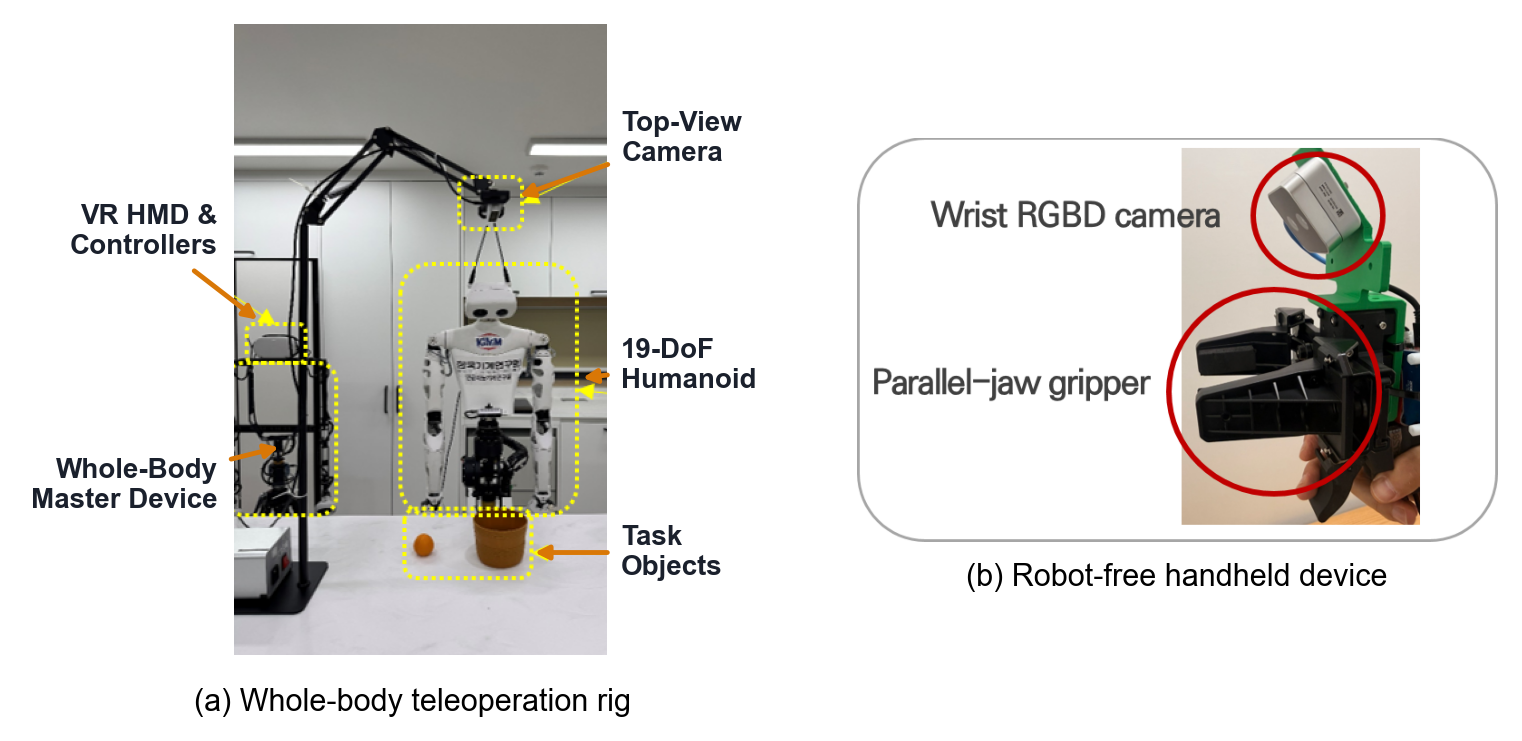}
  \caption{Dual demonstration interfaces: (a)~19-DoF whole-body VR
  teleoperation rig with a top-view camera, and (b)~custom robot-free
  handheld gripper module from our mobile stereo capture setup.}
  \label{fig:devices}
\end{figure}

\begin{figure}[t]
  \centering
  \includegraphics[width=0.88\columnwidth]{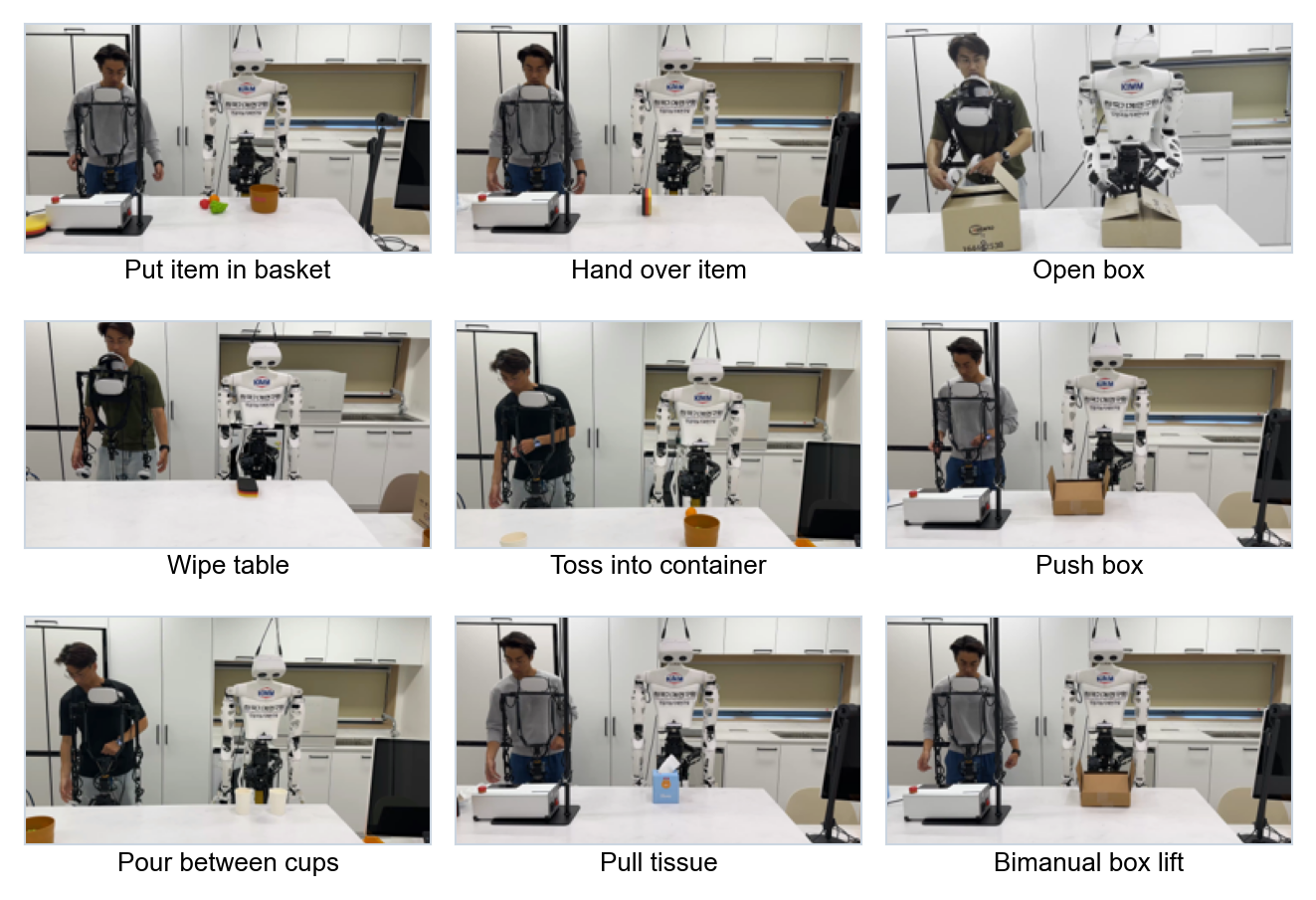}
  \caption{Representative table-top manipulation skills captured using
  the whole-body teleoperation rig.}
  \label{fig:teleopex}
\end{figure}

\textbf{Dual demonstration interfaces.} Task Extraction combines two
capture interfaces (\cref{fig:devices}) to cover both kinematics-aligned
and mobile dexterous tasks:
\begin{itemize}
  \item \emph{19-DoF whole-body VR teleoperation rig}
  (\cref{fig:devices}a): An operator controls an upper-body humanoid
  (dual arms, neck, waist, force-sensing parallel grippers, stereo head
  cameras, and an added occlusion-robust top-view camera) via a
  whole-body master device and VR HMD~\cite{cheng2024opentelevision}.
  Synchronized joint states, grip forces, and multi-view camera streams
  were collected across 10 table-top skills spanning pick-and-place,
  handover, wiping, pushing, pouring, and bimanual box lifting
  (\cref{fig:teleopex}).
  \item \emph{Custom mobile stereo handheld capture device}
  (\cref{fig:devices}b): Drawing inspiration from UMI~\cite{chi2024umi},
  we custom-engineered an enhanced robot-free handheld capture system
  combining left- and right-hand parallel-jaw grippers with stereo
  cameras across the left wrist, right wrist, and base viewpoints. This
  multi-camera stereo configuration enables operators to collect
  mobile manipulation demonstrations while walking naturally through
  the environment, capturing deformable (bed-blanket straightening),
  articulated bimanual (double-door opening), and fine-contact
  (appliance operation) tasks.
\end{itemize}

\begin{figure*}[t]
  \centering
  \includegraphics[width=0.90\textwidth]{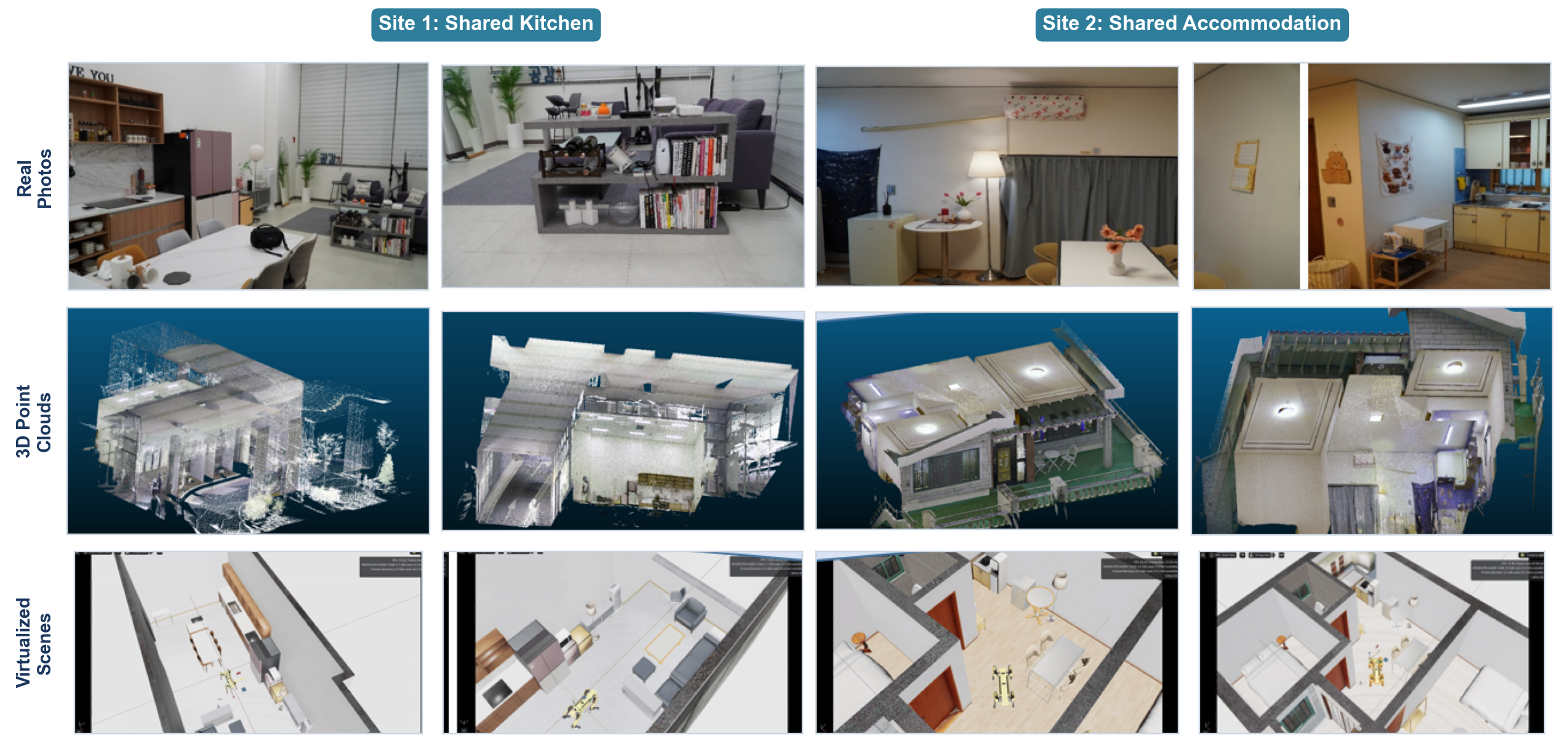}
  \caption{Three-stage Real-to-Sim reconstruction of two external daily
  sites: Site~1 (shared kitchen, left) and Site~2 (shared
  accommodation, right). Top: real photographs. Middle: dense 3D point
  clouds. Bottom: physics-enabled virtualized scenes with simulated
  robots.}
  \label{fig:virtualization}
\end{figure*}

\subsection{Scene Virtualization and Digital Twins}
\label{sec:framework:virtualization}

Collecting real-world demonstrations across every object layout and
failure mode incurs substantial time and operational cost, and
deliberately provoking collisions near fragile items is unsafe. Scene
Virtualization shifts large-scale exploration and synthetic data
generation into GPU-accelerated simulation
(e.g., Isaac Lab~\cite{mittal2025isaaclab} or
\texttt{mjwarp}~\cite{mjwarp2025}) across three layers: \emph{geometry
and appearance}, \emph{rigid/articulated physics}, and
\emph{sensor-matched robot embodiment}.

\textbf{Real-to-sim reconstruction.} To diversify training environments
beyond one site, we scan external daily spaces (a shared kitchen and a
shared accommodation) via a three-stage pipeline
(\cref{fig:virtualization}): (1)~3D scanning into dense colored point
clouds; (2)~segmentation into static structural elements and
scan-aligned textured object meshes; and (3)~simulator integration with
collision shapes, mass/friction parameters, and a matched robot model.
These two sites yielded 83 reusable object assets (41 and 42,
respectively) for composing varied simulation layouts.

\begin{figure*}[t]
  \centering
  \includegraphics[width=0.90\textwidth]{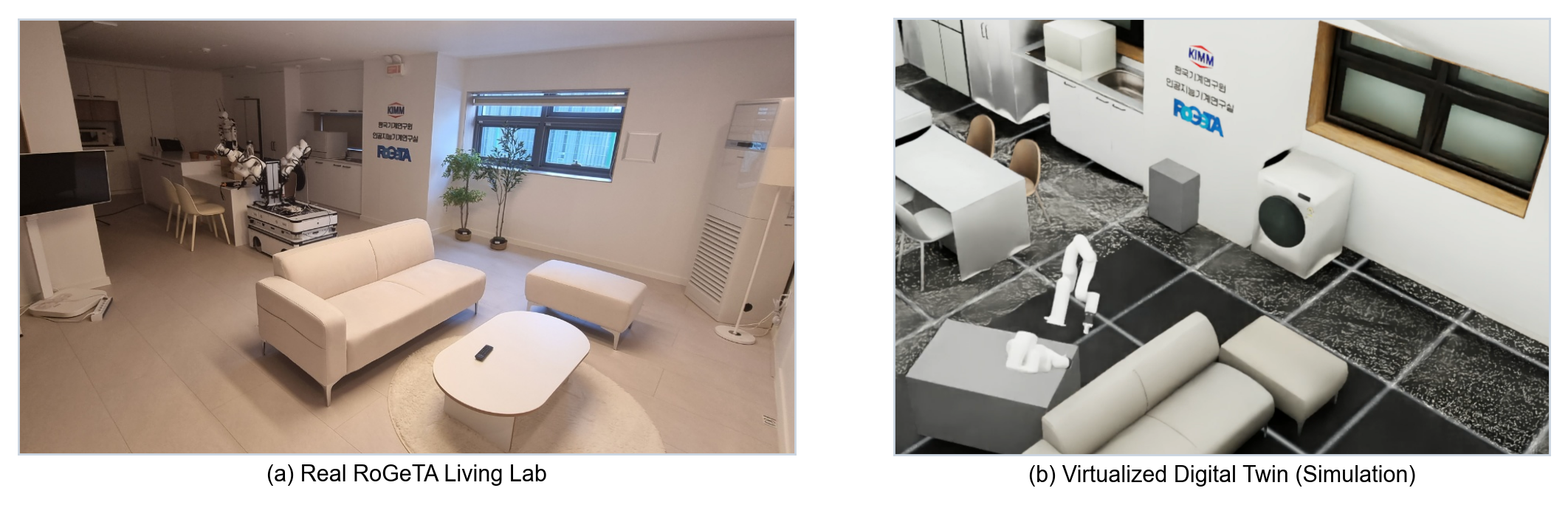}
  \caption{Corresponding deployment environments: (a)~physical RoGeTA
  Living Lab and (b)~its articulated, physics-enabled digital twin.}
  \label{fig:realsim_pair}
\end{figure*}

\begin{figure*}[t]
  \centering
  \subfloat[Placing a can into a bowl]{\includegraphics[width=0.32\textwidth]{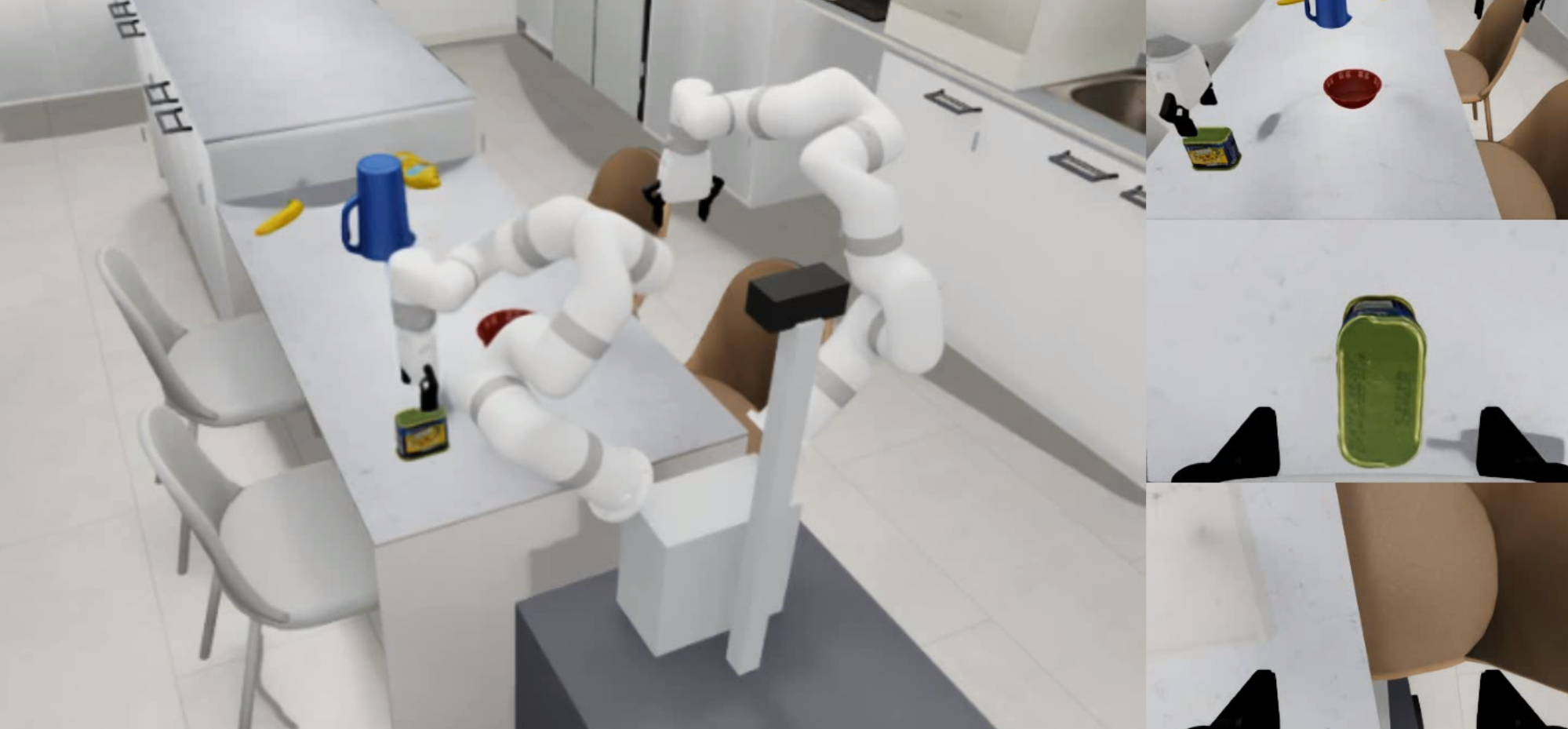}}\hfill
  \subfloat[Approaching an articulated wardrobe]{\includegraphics[width=0.32\textwidth]{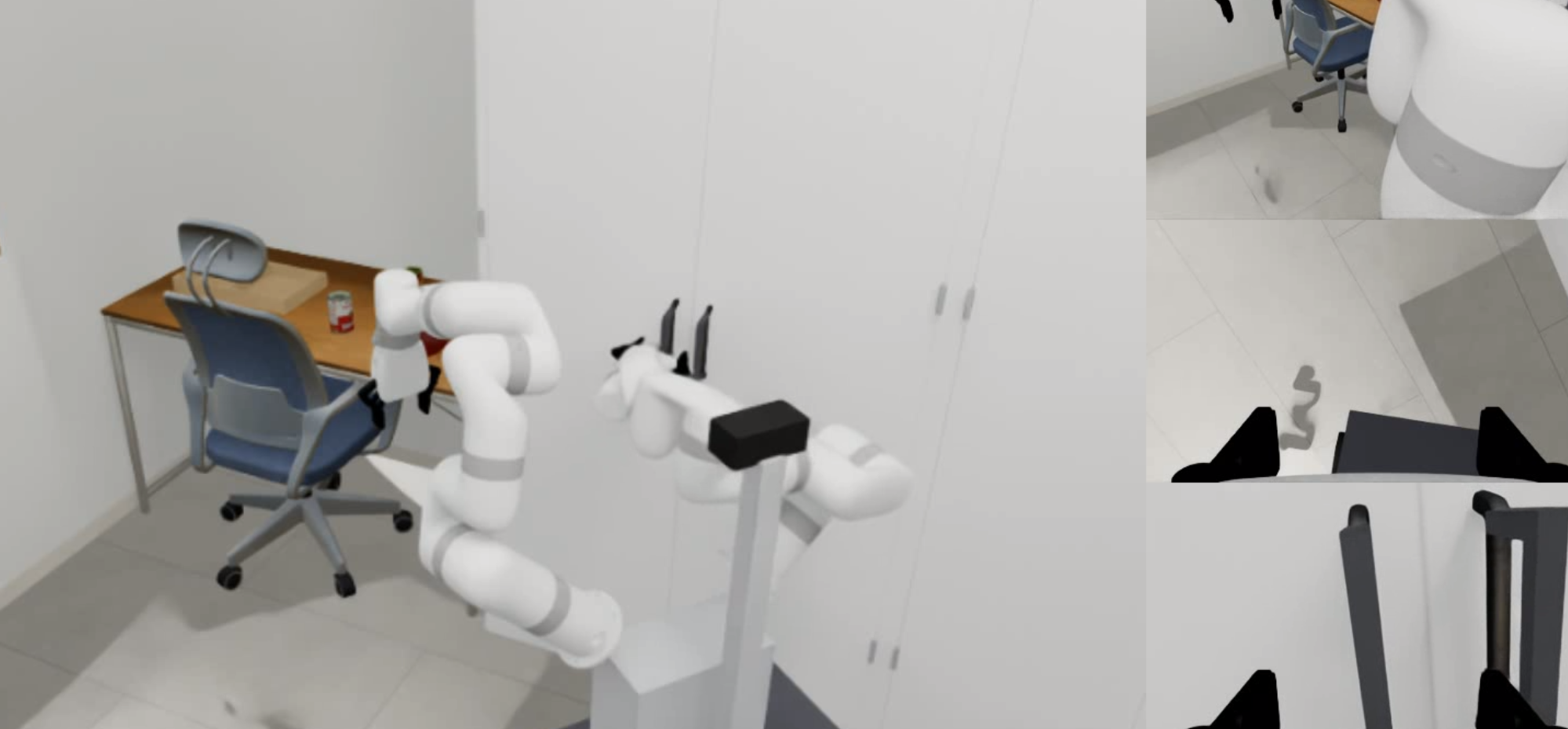}}\hfill
  \subfloat[Bimanual box handling]{\includegraphics[width=0.32\textwidth]{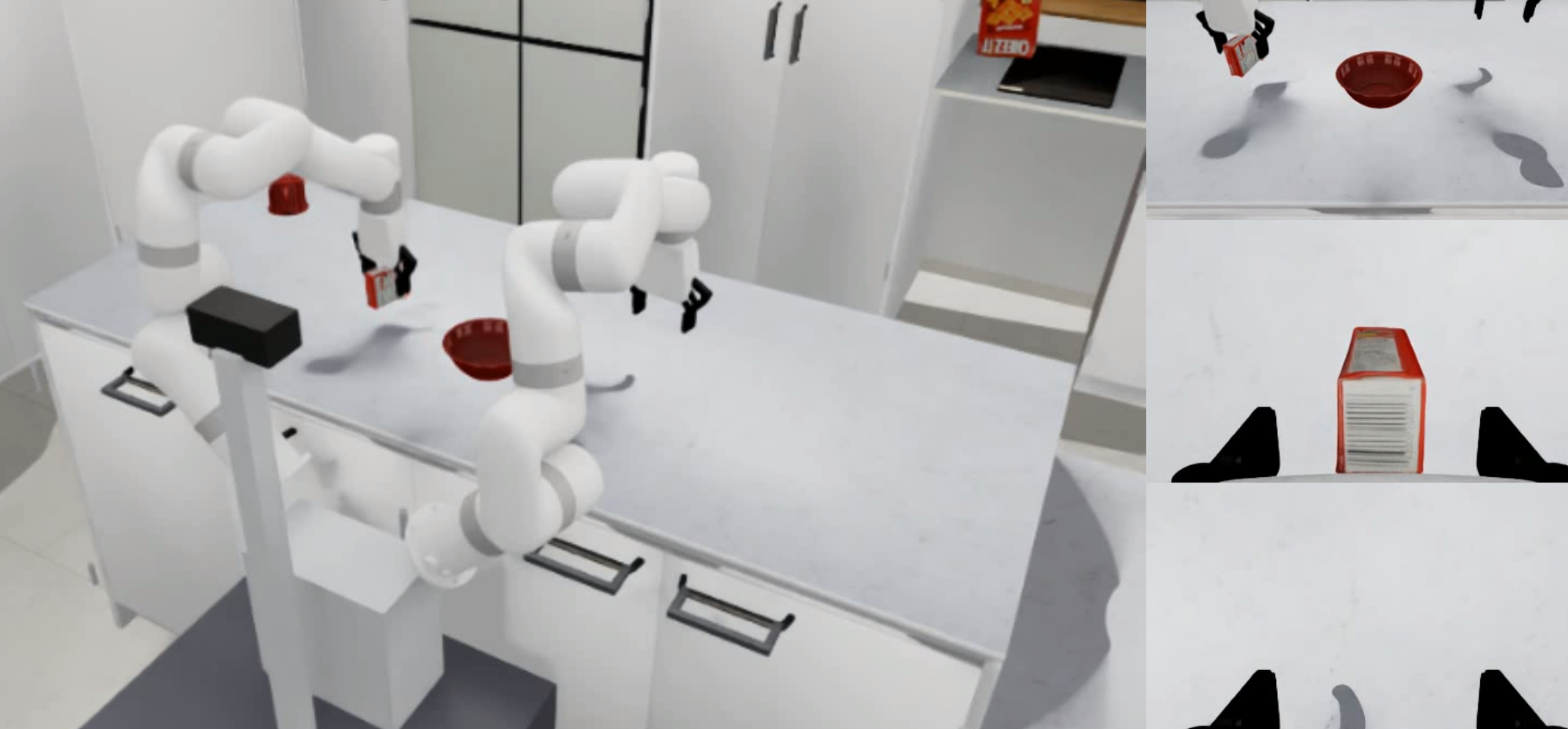}}
  \caption{Synthetic episodes generated in the Living Lab digital twin
  showing third-person views (left) paired with sensor-matched simulated
  head and dual-wrist camera streams (right).}
  \label{fig:simtasks}
\end{figure*}

\textbf{Articulated Living Lab twin, randomization, and task
generation.} We reconstructed the RoGeTA Living Lab with corresponding
room geometry, appliances, and explicitly articulated furniture
(revolute and prismatic joints with limits and damping for doors,
drawers, and wardrobes). \Cref{fig:realsim_pair} compares the real
Living Lab with its digital twin, and \cref{fig:simtasks} illustrates
synchronized third-person, head, and dual-wrist streams mirroring the
physical robot's sensors. Exposing the twin as a domain-randomized
family $\{\mathcal{E}_\xi\}$---varying lighting, textures, object
scales, initial poses, mass, and
friction~\cite{tobin2017domain,peng2018sim2real}---improves transfer
robustness. Furthermore, an LLM conditioned on the virtual scene graph
can synthesize candidate daily tasks automatically, while pre-execution
feasibility checks in simulation (verifying base navigability, kinematic
reachability, collision clearance, and graspability) filter out
unsolvable configurations prior to skill training.

\subsection{Real-to-Sim-to-Real Skill Learning}
\label{sec:framework:skill}

Within $\mathcal{S} = \mathcal{S}_{\text{conv}} \cup
\mathcal{S}_{\text{learn}}$, learned skills
$s \in \mathcal{S}_{\text{learn}}$ are formulated generally as
goal-conditioned visuomotor policies $\pi_s(a_t \mid o_t, g)$ (or
action-chunking variants predicting future trajectories over horizon
$H$) mapping multi-view camera observations and robot proprioception
$o_t$, together with a task or target specification $g$, to low-level
robot actions $a_t$ (e.g., arm poses, joint commands, gripper actions,
and optional local base motion). The framework does not restrict skills
to a single policy backbone or fixed action parameterization. During
simulation training, the physics engine additionally provides privileged
state $x_t$ (exact object poses, contact states, and physical
parameters).

The skill-learning pipeline is designed around the following staged
progression:
\begin{enumerate}
  \item \emph{Simulation demonstration and amplification.} Small sets of
  seed demonstrations recorded in the digital twin are segmented into
  object-centric sub-trajectories and replayed across randomized poses
  and environments $\mathcal{E}_\xi$, following MimicGen-style
  amplification~\cite{mandlekar2023mimicgen,jiang2025dexmimicgen},
  retaining successful rollouts to form $\mathcal{D}_{\text{sim}}$.
  \item \emph{Imitation learning.} An initial policy $\pi_\theta$ is
  trained on $\mathcal{D}_{\text{sim}}$ via supervised imitation
  learning,
  \begin{equation}
    \mathcal{L}_{\text{IL}}(\theta)
    = \mathbb{E}_{(o,g,a)\sim\mathcal{D}}
      \big[\ell\big(\pi_\theta(\cdot \mid o, g),\, a\big)\big],
    \label{eq:il}
  \end{equation}
  using expressive multimodal policy families---such as
  ACT~\cite{zhao2023aloha}, Diffusion Policy~\cite{chi2023diffusion},
  Flow Matching~\cite{lipman2023flow}, Diffusion Transformers
  (DiT)~\cite{peebles2023dit}, or fine-tuned VLA
  policies~\cite{black2025pi05,bjorck2025gr00t}---to capture varied
  demonstrations.
  \item \emph{Privileged RL with domain randomization (Optional).} When
  a skill requires additional robustness beyond demonstration coverage,
  the policy can optionally be refined via RL over randomized twins
  $\mathcal{E}_\xi$:
  \begin{equation}
    J(\theta) = \mathbb{E}_{\xi\sim p(\xi)}\,
      \mathbb{E}_{\tau\sim\pi_\theta,\,\mathcal{E}_\xi}
      \Big[\textstyle\sum_{t}\gamma^{t} r(x_t,a_t,g)\Big],
    \label{eq:rl}
  \end{equation}
  leveraging privileged rewards $r(x_t,a_t,g)$ through an asymmetric
  actor--critic $V(x_t)$~\cite{pinto2018asymmetric} or teacher--student
  distillation~\cite{chen2020learning,lee2020learning}, while an
  imitation regularizer preserves kinematically natural behaviors
  aligned with expert priors.
  \item \emph{Sim-and-real co-training.} Policies are co-trained on a
  mixture of simulated and real demonstrations~\cite{maddukuri2025cotraining},
  \begin{equation}
    \mathcal{L}_{\text{co}}(\theta)
    = \alpha\,\mathcal{L}_{\text{IL}}(\theta;\mathcal{D}_{\text{sim}})
    + (1-\alpha)\,\mathcal{L}_{\text{IL}}(\theta;\mathcal{D}_{\text{real}}),
    \label{eq:cotrain}
  \end{equation}
  balancing synthetic diversity with real sensor and contact statistics.
  \item \emph{Online real-world fine-tuning.} Residual hardware gaps
  (unmodeled friction or calibration offsets) can be corrected through
  sample-efficient human-in-the-loop online RL~\cite{luo2024hilserl},
  feeding corrective episodes back into $\mathcal{D}_{\text{real}}$.
\end{enumerate}

Validated skills are registered in $\mathcal{S}$ alongside conventional
routines with standardized preconditions and postconditions
(\cref{tab:primitives}), allowing the high-level LLM/VLM planner to
compose long-horizon tasks without end-to-end retraining.

\begin{figure*}[t]
  \centering
  \includegraphics[width=\textwidth]{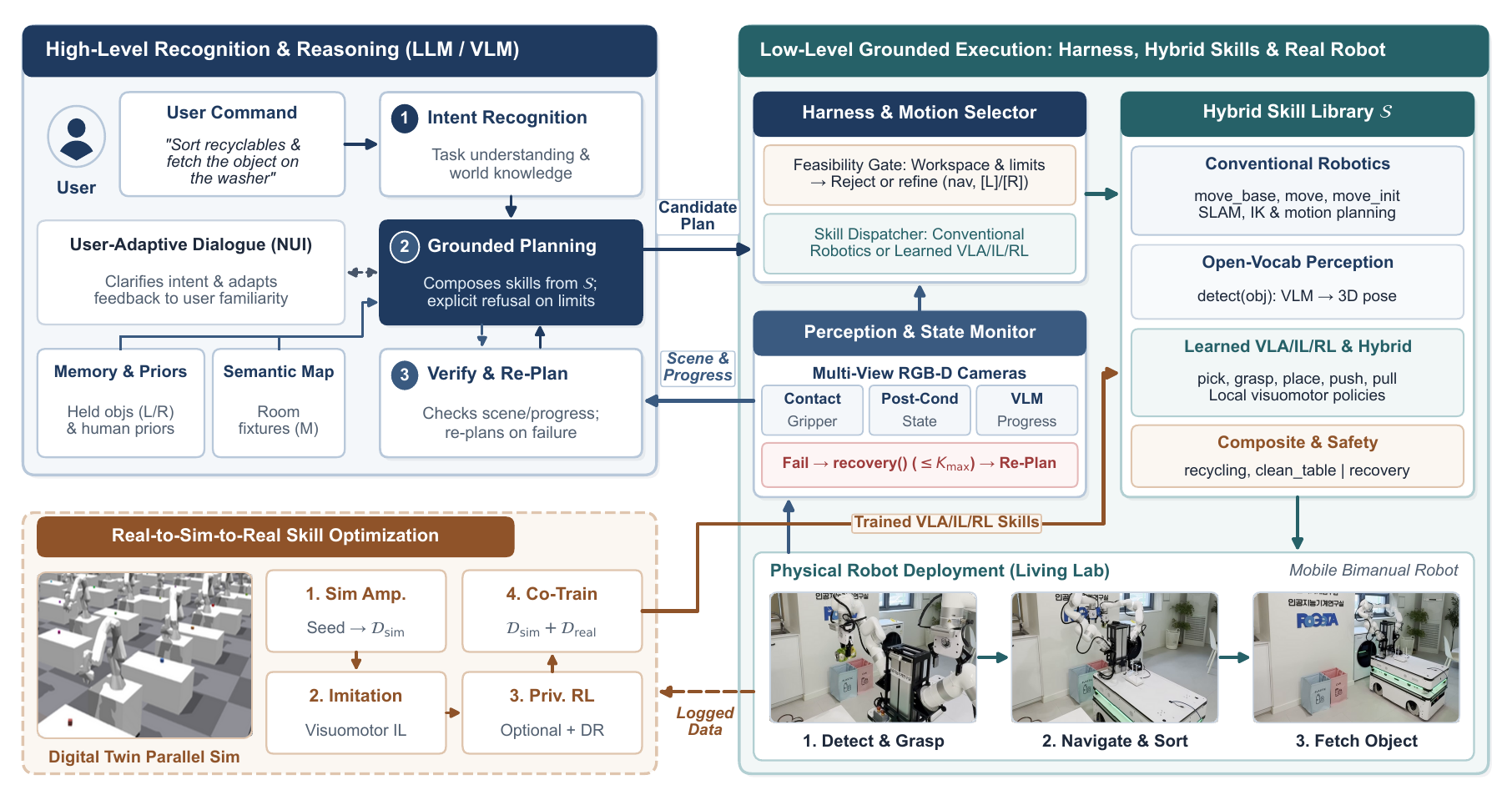}
  \caption{Hierarchical Task Execution architecture of \rogeta{}. High
  level (top left): an LLM/VLM performs intent recognition, grounded
  planning over $\mathcal{S}$, and closed-loop verification using
  embodiment/knowledge memory and a semantic map. Low level (right): a
  physical harness and motion selector dispatch conventional robotics
  and learned VLA/IL/RL skills under multi-view perception and 3-channel
  state monitoring, executing on the physical mobile bimanual robot.
  Learned skills are supplied by the Real-to-Sim-to-Real optimization loop
  (bottom left).}
  \label{fig:hier}
\end{figure*}

\subsection{Hierarchical Agentic Task Execution and Physical Harness}
\label{sec:framework:execution}

Task Execution implements the closed-loop control cycle
$\Pi = (\pi_{\text{high}}, \mathcal{H}, \mathcal{S})$ in two layers
(\cref{fig:hier}).

\textbf{High-level recognition and reasoning.} An LLM/VLM interprets
user intent, resolves ambiguity through user-adaptive dialogue (e.g.,
confirming steps explicitly with novices while providing concise
updates to experienced operators), synthesizes a grounded plan
$P = \pi_{\text{high}}(c, \mathcal{S}, M, \mathcal{K})$ strictly over
$\mathcal{S}$, and monitors execution progress. The planner prompt
(\cref{app:prompt}) grounds reasoning using six components: (1)~skill
interfaces and preconditions; (2)~spatial-relation rules; (3)~safe
manipulation invariants (detecting objects before interaction and
pre-positioning for clearance); (4)~few-shot exemplars; (5)~structured
\emph{memory and knowledge}; and (6)~explicit refusal
(\texttt{CANNOT\_EXECUTE} with rationale) when a task exceeds physical
or skill limits.

\textbf{Embodiment-aware and knowledge-accumulating memory.} Unlike
stateless planners, \rogeta{} maintains structured runtime context
comprising two complementary memory mechanisms (\cref{app:prompt}):
\begin{itemize}
  \item \emph{Embodiment state tracking}: The system explicitly tracks
  which object, if any, is currently held in the robot's left and right
  hands (\texttt{left\_hand}, \texttt{right\_hand}). Maintaining
  per-hand occupancy prevents invalid double-grasping, guides arm
  selection in bimanual workflows, and ensures held items are placed
  before reusing an occupied hand.
  \item \emph{Human prior knowledge and continual accumulation}: Human
  domain expertise---such as object-specific grasp heuristics, task
  ordering preferences, and daily conventions---can be injected as
  prior knowledge in $\mathcal{K}$. New procedures and preferences
  discovered during operation are appended over time, enabling
  progressive knowledge accumulation and personalization without model
  retraining.
\end{itemize}

\begin{table*}[t]
  \centering
  \caption{Hybrid primitive skill library $\mathcal{S} =
  \mathcal{S}_{\text{conv}} \cup \mathcal{S}_{\text{learn}}$ combining
  conventional robotic routines and learned VLA/IL/RL policies.}
  \label{tab:primitives}
  \footnotesize
  \begin{tabular}{@{}llp{0.34\textwidth}p{0.30\textwidth}@{}}
    \toprule
    Category & Skill (interface) & Effect & Precondition \\
    \midrule
    Perception   & \texttt{detect(obj)} & Estimate 3D pose of \texttt{obj} from multi-view RGB-D & \texttt{obj} within camera field of view \\
    \midrule
    \multirow{2}{*}{Arm motion} & \texttt{move(obj, params)} & Move end effector to target approach pose relative to \texttt{obj} & \texttt{obj} detected; target reachable \\
                 & \texttt{move\_init()} & Return arms to neutral home configuration & -- \\
    \midrule
    \multirow{6}{*}{Manipulation} & \texttt{pick(obj, params)} & Grasp \texttt{obj} (conventional or learned VLA/IL/RL) and lift & \texttt{obj} detected; gripper empty \\
                 & \texttt{grasp(obj, params)} & Close gripper on \texttt{obj} without lifting (e.g., handle) & \texttt{obj} detected; gripper empty \\
                 & \texttt{place(obj, params)} & Release held object at target relation to \texttt{obj} & Object held in gripper \\
                 & \texttt{push(obj, dir, dist)} & Push \texttt{obj} along \texttt{dir} by \texttt{dist} & \texttt{obj} detected \\
                 & \texttt{pull(obj, dir, dist)} & Pull grasped \texttt{obj} along \texttt{dir} by \texttt{dist} & \texttt{obj} grasped \\
                 & \texttt{press(obj)} & Press \texttt{obj} (e.g., button) & \texttt{obj} detected \\
    \midrule
    Mobility     & \texttt{move\_base(obj)} & Navigate mobile base near \texttt{obj} on semantic map $M$ & \texttt{obj} registered in $M$ \\
    \midrule
    Recovery     & \texttt{recovery()} & Re-detect, release/re-grasp, and restore a safe state & Failure flagged by state monitor \\
    \midrule
    \multirow{2}{*}{Composite} & \texttt{recycling()} & Identify and sort recyclables into corresponding bins & Bins registered in $M$ \\
                 & \texttt{clean\_table()} & Clear all detected items on the table into a container & Table detected \\
    \bottomrule
  \end{tabular}
\end{table*}

\textbf{Low-level hybrid execution, perception, and state monitoring.}
A motion selector dispatches each plan step $(s_i, \phi_i)$ to
$\mathcal{S}_{\text{conv}}$ (map navigation, IK, collision-free motion
planning) or $\mathcal{S}_{\text{learn}}$ (local visuomotor policies)
without restricting skills to a single coordinate parameterization
(\cref{tab:primitives}). Composite skills (\texttt{recycling},
\texttt{clean\_table}) package recurring multi-step routines to shorten
planning horizons. After \texttt{move\_base} approaches a fixture
registered in $M$, \texttt{detect} invokes the VLM on RGB images from
available onboard cameras (base, head, or wrist viewpoints) and lifts
the recognized target to a 3D pose using aligned depth, enabling
zero-shot handling of unseen objects and relocated layouts. A
three-channel \emph{state discriminator} evaluates
$z_t = \textsc{Monitor}(z_{\text{contact}}, z_{\text{post}}, z_{\text{vlm}})$
from gripper contact feedback, symbolic postconditions, and VLM visual
progress~\cite{huang2022innermonologue}; failures trigger
\texttt{recovery()} up to $K_{\max}$ attempts before escalating to
$\pi_{\text{high}}$ for re-planning (\cref{alg:exec}).

\begin{algorithm}[t]
  \caption{Hierarchical agentic execution with harness and recovery}
  \label{alg:exec}
  \footnotesize
  \begin{algorithmic}[1]
    \Require command $c$, hybrid library $\mathcal{S}$, map $M$, memory $\mathcal{K}$, state $q_t$
    \State $P \gets \pi_{\text{high}}(c, \mathcal{S}, M, \mathcal{K})$
    \State $\tilde{P} \gets \mathcal{H}(P, q_t, M)$ \Comment{feasibility check \& physical refinement}
    \If{$\tilde{P} = \texttt{CANNOT\_EXECUTE}$}
      \State \Return structured explanation via NUI agent
    \EndIf
    \For{each step $(s_i, \phi_i) \in \tilde{P}$}
      \State $k \gets 0$
      \Repeat
        \State dispatch $s_i(\phi_i) \in \mathcal{S}_{\text{conv}} \cup \mathcal{S}_{\text{learn}}$ via motion selector
        \State $z \gets \textsc{Monitor}(z_{\text{contact}}, z_{\text{post}}, z_{\text{vlm}})$
        \If{$z = \text{fail}$} \State \texttt{recovery}$()$; $k \gets k+1$ \EndIf
      \Until{$z = \text{success}$ \textbf{or} $k > K_{\max}$}
      \If{$z = \text{fail}$}
        \State $P \gets \textsc{Replan}_{\pi_{\text{high}}}(c, \text{failure}, M, \mathcal{K})$; goto line 2
      \EndIf
    \EndFor
  \end{algorithmic}
\end{algorithm}

\begin{figure*}[t]
  \centering
  \includegraphics[width=0.84\textwidth]{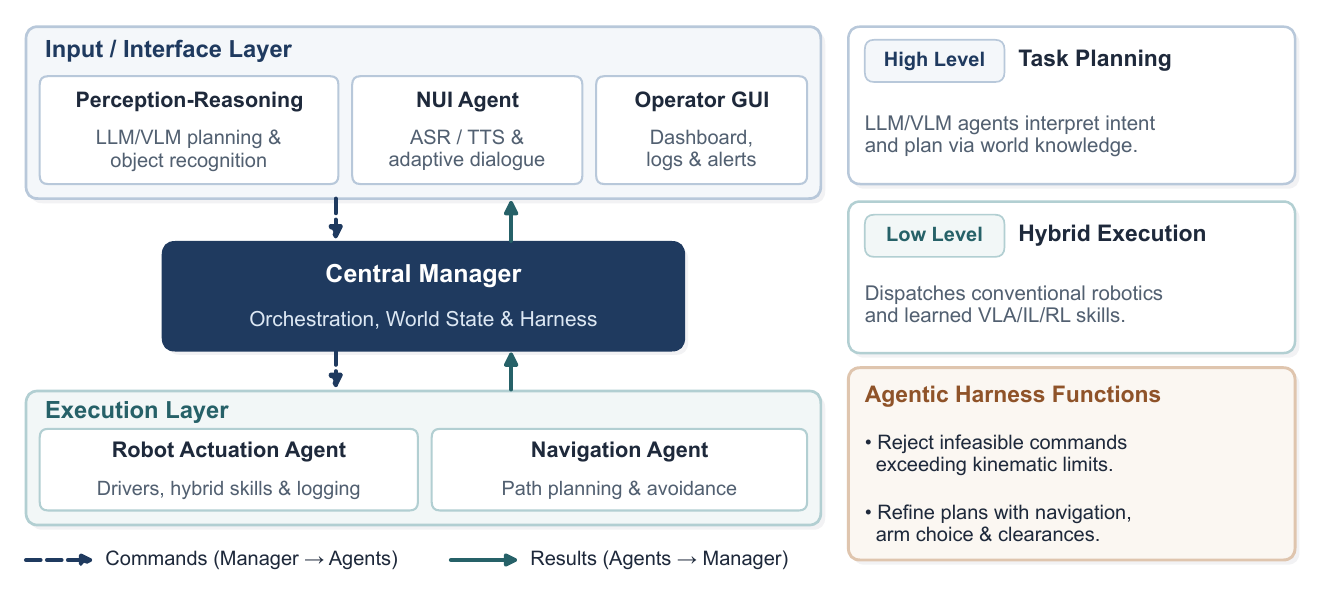}
  \caption{Agentic architecture and physical harness of \rogeta{}. The
  input/interface layer (top left) and execution layer (bottom left)
  communicate strictly via the central manager (dashed: commands; solid:
  results). Right: functional separation between high-level task
  planning, low-level hybrid skill execution, and harness-enforced
  physical safety.}
  \label{fig:harness}
\end{figure*}

\textbf{Agentic architecture and physical harness $\mathcal{H}$.}
Consistent with recent harness design principles for robotic
agents~\cite{lai2026agenticrobotics}, \rogeta{} encapsulates the
planner inside a decoupled multi-agent architecture coordinated by a
central manager (\cref{fig:harness}). The \emph{input/interface layer}
hosts the perception-reasoning agent, NUI agent (ASR/TTS and adaptive
dialogue), and operator GUI, while the \emph{execution layer} hosts the
robot actuation agent and navigation agent. Because all communication
passes through the central manager, individual skills can be upgraded
independently. Prior to execution, the harness operator $\mathcal{H}$
enforces (1)~\emph{infeasible-command rejection} (blocking undefined
skills, unreachable workspaces, or object dimensions exceeding gripper
aperture) and (2)~\emph{physically grounded plan refinement} (inserting
missing \texttt{move\_base} steps, assigning left/right arms using
embodiment state, and adjusting clearances). Optionally, execution
episodes (multi-view sensor streams, skill calls, monitor outcomes, and
recoveries) can be logged into $\mathcal{D}_{\text{real}}$ and
$\mathcal{K}$ to support continual improvement.

% =====================================================================
\section{Implementation and Experimental Validation}
\label{sec:experiments}
% =====================================================================

We validate \rogeta{} across two complementary settings: (1)~a
controlled simulation benchmark in the Living Lab digital twin comparing
hierarchical decomposition against end-to-end visuomotor policies, and
(2)~real-world long-horizon deployments on a mobile bimanual manipulator
in the physical Living Lab.

\subsection{Hardware Platform and Local LLM/VLM Stack}
\label{sec:experiments:system}

\begin{figure}[t]
  \centering
  \includegraphics[width=0.60\columnwidth]{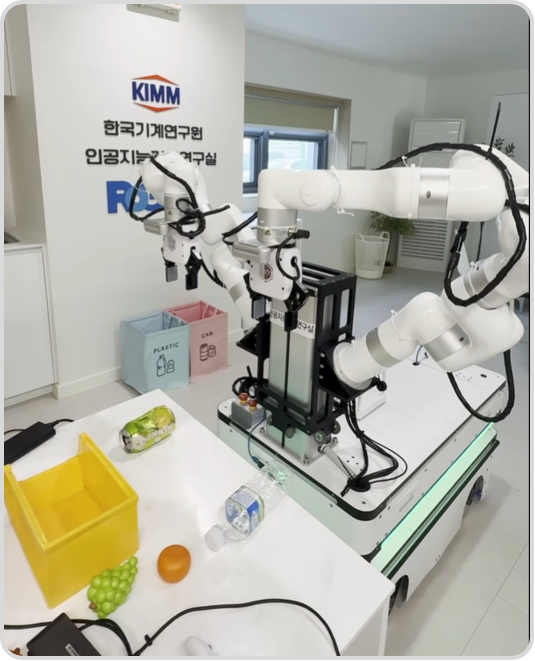}
  \caption{Mobile bimanual manipulator (omnidirectional base, dual
  xArm~7 arms, multi-view RGB-D cameras) operating in the RoGeTA Living
  Lab with recycling bins visible in the background.}
  \label{fig:robot}
\end{figure}

\textbf{Mobile bimanual manipulator.} Physical experiments are performed
on a custom mobile bimanual platform (\cref{fig:robot}) combining an
omnidirectional mobile base, dual 7-DoF UFACTORY xArm~7
arms~\cite{xarm7} equipped with parallel-jaw grippers, and Intel
RealSense D435 RGB-D cameras~\cite{realsense} providing multi-view base
and wrist perception.

\textbf{Local LLM/VLM compute and software.} Although \rogeta{} can
connect to hosted cloud LLM APIs, our deployment executes open-weight
local models---such as Gemma and Qwen families---directly on a
laptop-level GPU (NVIDIA RTX 5080 Mobile GPU) for task planning,
open-vocabulary object recognition, and visual progress monitoring.
Running models locally ensures immediate responsiveness, reliable
operation under communication constraints, and data security in daily
settings. The five agents of \cref{sec:framework:execution} operate as
decoupled processes coordinated by the central manager. All physical
trials take place in the RoGeTA Living Lab (\cref{sec:framework:extraction})
using a pre-built semantic map $M$ registering major fixtures (tables,
washing machine, and recycling bins).

\begin{figure*}[t]
  \centering
  \includegraphics[width=0.96\textwidth]{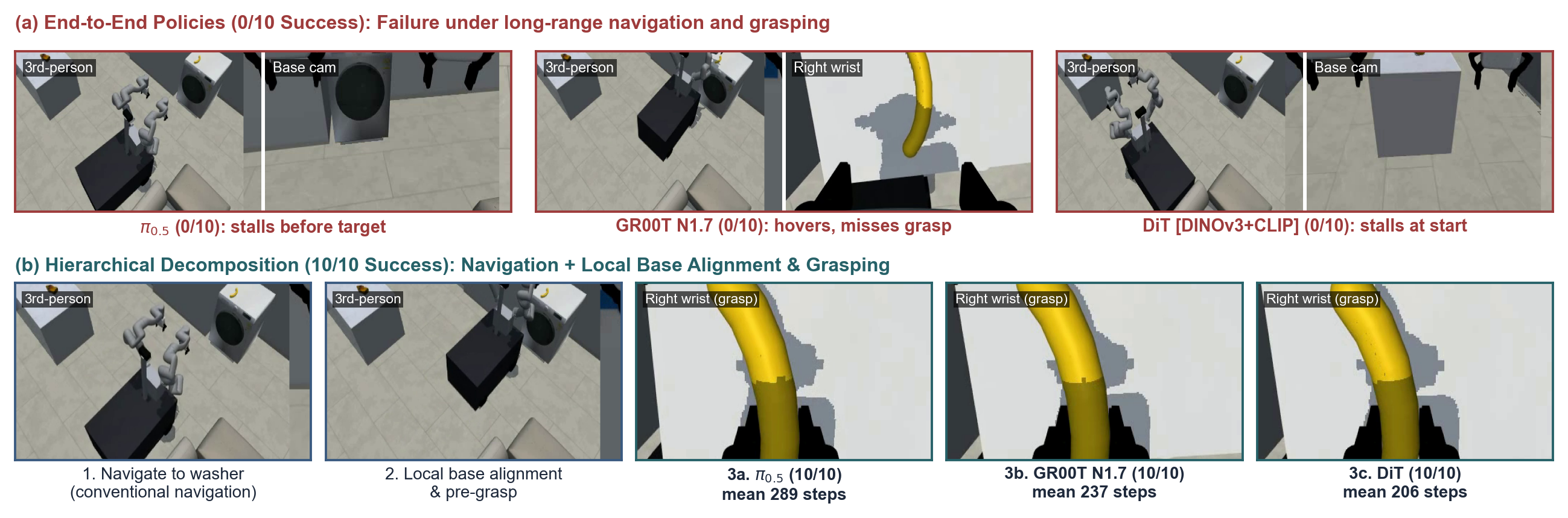}
  \caption{Simulation comparison of end-to-end vs. hierarchical control
  on picking a banana from the washing machine. (a)~End-to-end policies
  fail in all trials (0/10): $\pi_{0.5}$ and DiT stall due to
  compounding navigation drift, while GR00T~N1.7 approaches the
  appliance but hovers without closing a grasp. (b)~Under \rogeta{}'s
  hierarchical decomposition (conventional navigation followed by
  learned local base alignment and grasping), all three policies succeed
  in 10/10 trials, with DiT~(DINOv3+CLIP) completing the grasp in the
  fewest mean steps (206 vs.\ 237 and 289).}
  \label{fig:sim_exp}
\end{figure*}

\subsection{Simulation Study: Hierarchical vs. End-to-End Policies}
\label{sec:experiments:sim}

\textbf{Experimental setting.} To evaluate \rogeta{}'s hierarchical
decomposition against monolithic end-to-end visuomotor control under a
matched demonstration set, we benchmarked a room-scale
mobile-manipulation task in the Living Lab digital twin: navigating from
the living area to the washing machine and picking up a banana placed on
its top surface. A multi-task simulation dataset of 138 training
episodes and 35 validation episodes was collected in the Living Lab
twin, of which 66 training episodes correspond to the target
banana-picking task.

All policies share an identical observation and action interface:
\begin{itemize}
  \item \emph{Observation $o_t$}: three RGB streams (base, left wrist,
  and right wrist at native $120 \times 212$ resolution), proprioceptive
  state $q_t$ (base pose, dual-arm poses and joint angles, gripper
  state), and the natural-language task instruction.
  \item \emph{Action chunk $\mathbf{a}_{t:t+H}$}: omnidirectional base
  velocities $(v_x, v_y, \omega)$ jointly with arm poses and gripper
  commands, predicting $H=40$ steps and executing $H_e=10$ steps
  receding-horizon.
\end{itemize}
We compared three representative visuomotor policy architectures across
10 evaluation trials each under identical training conditions:
(1)~$\pi_{0.5}$~\cite{black2025pi05}, (2)~GR00T~N1.7~\cite{bjorck2025gr00t},
and (3)~a compact Diffusion Transformer (DiT)~\cite{peebles2023dit}
conditioned on frozen DINOv3~\cite{simeoni2025dinov3} visual features
and CLIP~\cite{radford2021clip} language embeddings. Each backbone was
evaluated in two regimes: \emph{end-to-end} (a single policy executes
the entire room-scale episode) and \emph{hierarchical} (conventional
navigation brings the robot into the target vicinity, after which the
learned policy executes local base alignment and grasping).

\begin{table}[t]
  \centering
  \caption{Simulation benchmark on picking a banana from the washing
  machine (10 trials/model; 138 train / 35 val episodes, 66 target-task
  episodes).}
  \label{tab:sim_exp}
  \footnotesize
  \setlength{\tabcolsep}{3.5pt}
  \resizebox{\columnwidth}{!}{%
  \begin{tabular}{@{}lcccc@{}}
    \toprule
    \multirow{2}{*}{Policy backbone} & \multicolumn{2}{c}{End-to-End} & \multicolumn{2}{c}{Hierarchical (\rogeta{})} \\
    \cmidrule(lr){2-3}\cmidrule(lr){4-5}
     & Success & Steps & Success & Mean steps \\
    \midrule
    $\pi_{0.5}$~\cite{black2025pi05} & 0/10 (0\%) & -- & \textbf{10/10 (100\%)} & 289 \\
    GR00T~N1.7~\cite{bjorck2025gr00t} & 0/10 (0\%) & -- & \textbf{10/10 (100\%)} & 237 \\
    DiT (DINOv3+CLIP) & 0/10 (0\%) & -- & \textbf{10/10 (100\%)} & \textbf{206} \\
    \bottomrule
  \end{tabular}}
\end{table}

\textbf{Results and analysis.} As summarized in \cref{tab:sim_exp} and
\cref{fig:sim_exp}, \emph{all three end-to-end policies failed in every
trial (0/10)}. Qualitative inspection reveals two primary failure modes:
(i)~\emph{compounding spatial drift} during room-scale transit drives
$\pi_{0.5}$ and DiT into out-of-distribution base poses, causing them to
stall before reaching the washing machine; and (ii)~\emph{conflicting
visual--action scales} between coarse global navigation and
fine wrist-camera grasping cause GR00T~N1.7 to reach the appliance yet
hover indefinitely above the banana without completing the grasp.

By contrast, when conventional navigation ($\mathcal{S}_{\text{conv}}$)
handles global transit and the learned skill ($\mathcal{S}_{\text{learn}}$)
handles local base-aligned grasping, \emph{every policy rises from 0\%
to 100\% success (10/10)} on the same training episodes. Moreover, the
compact DiT~(DINOv3+CLIP) skill achieves the shortest execution horizon
(\textbf{206 mean steps}), completing the grasp 13.1\% faster than
GR00T~N1.7 (237 steps) and 28.7\% faster than $\pi_{0.5}$ (289 steps).
Once global navigation and task sequencing are decoupled via
conventional robotics and LLM/VLM planning, dense spatial visual
representations (DINOv3) paired with a lightweight action head yield
tighter, faster local manipulation trajectories than larger
multi-billion-parameter VLAs.

\begin{figure*}[t]
  \centering
  \includegraphics[width=0.98\textwidth]{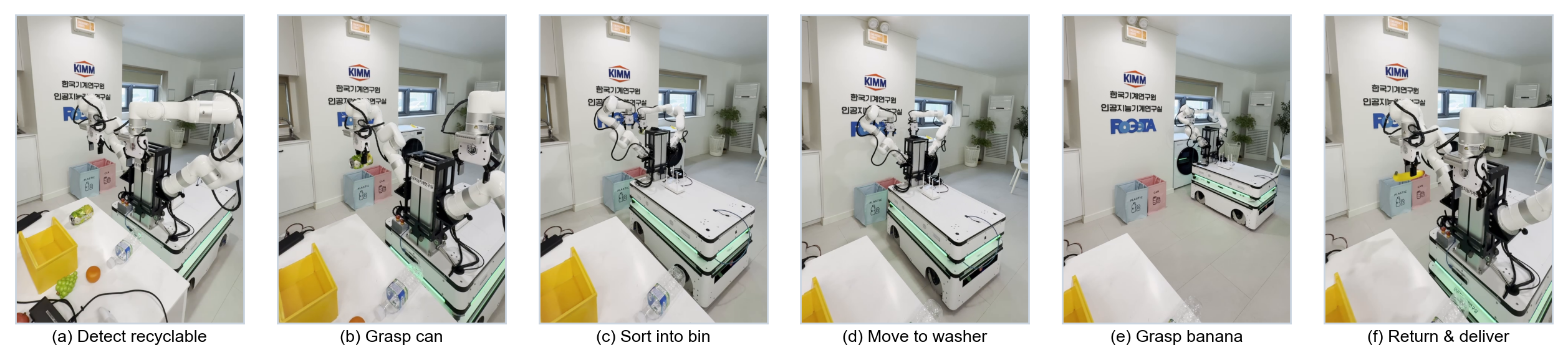}
  \caption{Real-world multi-stage long-horizon execution in the RoGeTA
  Living Lab: (a)~detecting a recyclable can on the table, (b)~grasping
  the can, (c)~navigating to the recycling zone and sorting it into the
  can bin, (d)~navigating to the washing machine, (e)~recognizing and
  grasping the banana on the washing machine, and (f)~returning to
  deliver the banana.}
  \label{fig:long_horizon_real}
\end{figure*}

\begin{figure*}[t]
  \centering
  \resizebox{0.98\textwidth}{!}{%
  \begin{tikzpicture}[
      font=\scriptsize\ttfamily,
      node distance=1.8mm,
      sk/.style={draw, rounded corners=1.5pt, align=center, inner sep=2pt, minimum height=8mm, text width=#1},
      sk/.default=25.5mm,
      nav/.style={sk, fill=orange!18},
      per/.style={sk, fill=blue!12},
      man/.style={sk, fill=green!14},
      arm/.style={sk, fill=black!7},
      arr/.style={-{Stealth[length=1.6mm]}},
      lbl/.style={font=\footnotesize\bfseries\sffamily, anchor=east, align=right, text width=22mm},
    ]
    % ---------------- Task 1 ----------------
    \node[lbl] (l1) {Task 1\\\normalfont\sffamily\scriptsize ``Sort the\\recyclables''};
    \node[per, right=2mm of l1] (b1) {detect(can)\\detect(bottle)};
    \node[man, right=of b1] (b2) {pick(can){\rmfamily\tiny~[L]}\\pick(bottle){\rmfamily\tiny~[R]}};
    \node[nav, right=of b2] (b3) {move\_base(\\recycle\_bins)};
    \node[per, right=of b3] (b4) {detect(can\_bin)\\detect(pl\_bin)};
    \node[man, right=of b4] (b5) {place(can\_bin){\rmfamily\tiny~[L]}};
    \node[man, right=of b5] (b6) {place(pl\_bin){\rmfamily\tiny~[R]}};
    \node[arm, right=of b6] (b7) {move\_init()};
    \foreach \i/\j in {b1/b2,b2/b3,b3/b4,b4/b5,b5/b6,b6/b7} \draw[arr] (\i) -- (\j);

    % ---------------- Task 2 ----------------
    \node[lbl, below=6mm of l1] (l2) {Task 2\\\normalfont\sffamily\scriptsize ``Bring the banana\\on the washer''};
    \node[nav, right=2mm of l2, text width=25.5mm] (a1) {move\_base(\\washing\_machine)};
    \node[per, right=of a1] (a2) {detect(banana)\\{\rmfamily\tiny VLM recog.$\rightarrow$3D}};
    \node[arm, right=of a2] (a3) {move(banana,\\approach)};
    \node[man, right=of a3] (a4) {pick(banana)};
    \node[arm, right=of a4] (a5) {move\_init()};
    \node[nav, right=of a5] (a6) {move\_base(\\user)};
    \foreach \i/\j in {a1/a2,a2/a3,a3/a4,a4/a5,a5/a6} \draw[arr] (\i) -- (\j);

    % ---------------- Monitor band ----------------
    \node[draw, dashed, rounded corners, fill=red!5, font=\scriptsize\sffamily, align=center,
          below=4.5mm of a4, minimum width=130mm] (mon)
          {State discriminator: contact (grip feedback) $\cdot$ post-condition $\cdot$ VLM progress check
           $\;\Rightarrow\;$ \texttt{recovery()} / re-plan on failure};
    \draw[arr, dashed, red!60!black] (a4.south) -- (a4.south |- mon.north);
    \draw[arr, dashed, red!60!black] (a2.south) -- (a2.south |- mon.north);

    % ---------------- Legend ----------------
    \node[nav, text width=15mm, minimum height=4mm, font=\tiny\sffamily, below=2.5mm of mon.south west, anchor=north west] (k1) {navigation};
    \node[per, text width=15mm, minimum height=4mm, font=\tiny\sffamily, right=2mm of k1] (k2) {perception};
    \node[arm, text width=15mm, minimum height=4mm, font=\tiny\sffamily, right=2mm of k2] (k3) {arm motion};
    \node[man, text width=15mm, minimum height=4mm, font=\tiny\sffamily, right=2mm of k3] (k4) {manipulation};
  \end{tikzpicture}}
  \caption{Representative skill plans synthesized by the LLM/VLM planner
  and refined by the physical harness ([L]/[R] arm assignments) for
  long-horizon recycling and fetch-and-deliver tasks.}
  \label{fig:longhorizon}
\end{figure*}
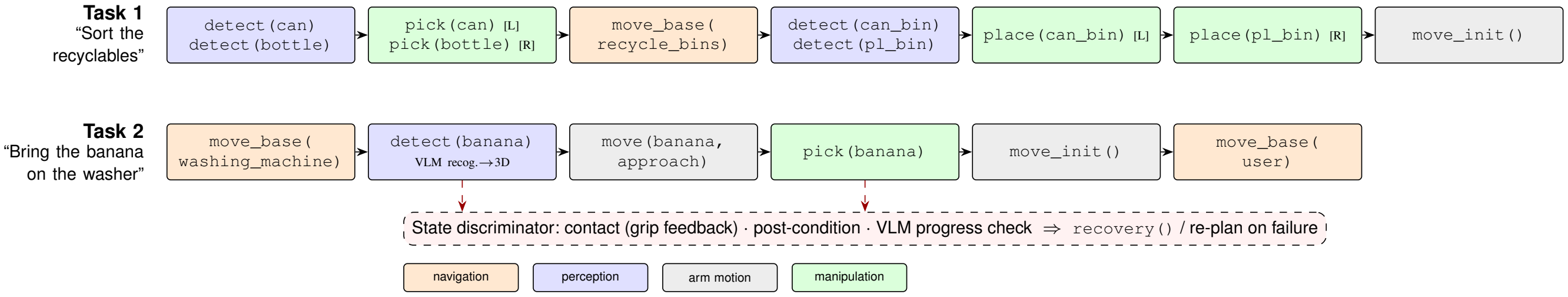

\subsection{Real-World Long-Horizon Demonstrations}
\label{sec:experiments:real}

We evaluated the integrated \rogeta{} framework on the physical mobile
bimanual manipulator in the Living Lab across tasks of increasing
horizon: atomic manipulation (\emph{pick}, \emph{push}, \emph{press}),
cluttered table clearing, and multi-stage long-horizon service tasks.

\textbf{Multi-stage long-horizon daily scenario.}
\Cref{fig:long_horizon_real} shows an integrated physical sequence
combining recyclable sorting and cross-room fetch-and-deliver:
\begin{enumerate}
  \item \emph{Recyclable recognition and sorting}: The robot recognizes
  a recyclable aluminum can on the table in front of it via multi-view
  VLM recognition, grasps the can, navigates to the recycling zone
  using $M$, identifies the matching bin, and deposits the item.
  \item \emph{Washing-machine fetch-and-deliver}: Immediately afterward,
  the robot navigates to the washing machine, localizes the yellow
  banana on its top surface via VLM-based object recognition and 3D
  depth lifting, grasps and lifts the banana, and returns to deliver it
  to the user.
\end{enumerate}
\Cref{fig:longhorizon} depicts the skill plans synthesized by
$\pi_{\text{high}}$ and refined by $\mathcal{H}$ for these long-horizon
tasks, with every manipulation step verified by the state discriminator.

\textbf{Real-world performance.} Across internal physical evaluations on
table clearing and long-horizon recycling and fetch-and-deliver tasks,
the integrated system achieved a success rate above 90\%. Because
targets are recognized zero-shot by the VLM and lifted to live 3D poses,
the robot handled unseen object instances, displaced object positions,
and substituted categories without retraining. Transient failures such
as grasp slips or partial occlusions were intercepted by the state
discriminator and resolved through \texttt{recovery()} or re-planning.

% =====================================================================
\section{Discussion and Future Work}
\label{sec:discussion}
% =====================================================================

\subsection{Technical Insights}

\textbf{Hybrid hierarchy outperforms monolithic end-to-end scaling.}
Our simulation benchmark (\cref{sec:experiments:sim}) provides direct
empirical evidence against treating room-scale mobile manipulation as a
single end-to-end learning problem. On an identical set of demonstration
episodes, end-to-end VLAs and DiT policies all scored 0/10, whereas
pairing conventional navigation with learned local base-aligned grasping
lifted all three models to 10/10 and enabled a compact DiT~(DINOv3+CLIP)
to execute 13--29\% faster than multi-billion-parameter VLAs.

\textbf{System-level harnesses and memory govern physical reliability.}
Achieving a real-world success rate above 90\% on multi-stage daily
tasks depends strongly on the infrastructure surrounding the models:
semantic maps that place cameras within reliable recognition range,
embodiment-state and prior-knowledge memory that prevent bimanual
conflicts, physical harness checks $\mathcal{H}$ that block unsafe
requests and refine plans, and multi-modal state monitoring that catches
errors early.

\textbf{Matched digital twins accelerate pre-validation.} Reconstructing
the target deployment space with articulated furniture and matched
cameras enables LLM-guided task synthesis and pre-execution feasibility
checks, narrowing the sim-to-real gap prior to physical trials.

\subsection{Limitations and Open Challenges}

\textbf{Pre-mapped navigation dependence.} Global mobility currently
relies on a pre-built semantic map $M$. While close-range VLM
recognition tolerates displaced manipulable items, major furniture
rearrangements or unmapped rooms require online semantic mapping.

\textbf{Deformable and constrained-contact skill coverage.} Long-horizon
planning over $\mathcal{S}$ can only compose skills available in the
library. Tasks involving cloth, bedding, or stiff articulated mechanisms
require expanding $\mathcal{S}_{\text{learn}}$ through mobile handheld
demonstrations and optional privileged sim-to-real RL.

\textbf{Cross-embodiment transfer and local model constraints.}
Transferring demonstrations from the 19-DoF upper-body teleoperation rig
to the dual-xArm mobile manipulator requires kinematic retargeting or
embodiment-agnostic end-effector representations. Additionally, while
local LLM/VLM execution (e.g., Gemma/Qwen on a laptop-level NVIDIA RTX
5080 Mobile GPU) provides responsiveness, connectivity independence, and
security, compact models still require structured prompting and harness
validation to ensure consistent outputs.

\subsection{Future Work}

Future work will advance \rogeta{} along four directions: (1)~expanding
$\mathcal{S}_{\text{learn}}$ across the full 20-task taxonomy with
emphasis on deformable and articulated skills; (2)~integrating online
semantic mapping for dynamic, unmapped environments; (3)~conducting
controlled ablations across the staged Real-to-Sim-to-Real pipeline
(including optional privileged RL, sim-and-real co-training, and online
fine-tuning) and quantifying harness accuracy; and (4)~continuing to
expand our public releases of demonstration datasets and virtualized
daily environments---building on the initial subset already released---%
to support reproducible service-robotics research.

% =====================================================================
\section{Conclusion}
\label{sec:conclusion}
% =====================================================================

We presented \rogeta{}, a hierarchical Real-to-Sim-to-Real agentic AI
framework for general-purpose robotic tasks in everyday environments.
By combining high-level LLM/VLM recognition and planning (deployed on
local compute when responsiveness, connectivity, and security are
essential), embodiment- and knowledge-aware memory, a physical execution
harness, and a hybrid primitive skill library integrating conventional
robotics with learned VLA/IL/RL policies, \rogeta{} mitigates the
compounding-error and data-efficiency bottlenecks of monolithic
end-to-end control. Three core modules---Task Extraction, Scene
Virtualization, and Task Execution---connect a full-scale daily Living
Lab with articulated digital twins supporting LLM-guided task synthesis
and feasibility pre-validation. In simulation, hierarchical
decomposition substantially improved mobile-manipulation reliability and
execution efficiency over end-to-end visuomotor policies. On a physical
mobile bimanual robot in the Living Lab, the integrated system achieved
a success rate above 90\% across table clearing and multi-stage
long-horizon recycling and fetch-and-deliver tasks. Building on the
initial datasets and virtualized environments already released, future
work will broaden deformable and articulated skill coverage, enable
adaptation to unmapped spaces, and continue expanding public resources
for the robotics community.

\section*{LLM Usage Statement}
Large language models (Claude and Gemini) were used to assist with the
language refinement of this manuscript, primarily for grammar correction,
academic phrasing, and improving clarity and conciseness. All generated
suggestions were reviewed and revised by the authors, who take full
responsibility for the final content of the manuscript.

\bibliographystyle{IEEEtran}
\bibliography{references}

\appendices
% =====================================================================
\section{Task Planner Prompt}
\label{app:prompt}
% =====================================================================

\Cref{lst:prompt} presents a simplified template of the structured task
planner prompt used by $\pi_{\text{high}}$ (\cref{sec:framework:execution}).
Placeholder context blocks are populated at run time by the central
manager with the semantic map $M$, the robot's current embodiment state
(tracking which object, if any, is held in each hand), and accumulated
human prior knowledge and user preferences $\mathcal{K}$.

\begin{lstlisting}[style=prompt, caption={Simplified task planner prompt template with embodiment state and accumulated knowledge memory.}, label={lst:prompt}, captionpos=b]
ROLE
You are a robot task planner. Use ONLY the primitive
skills below. Any action not directly executable must:
 (1) be decomposed into these primitives, or
 (2) return: CANNOT_EXECUTE: <reason>.

PRIMITIVE SKILLS (arm in {left, right}; default: free)
 detect(obj)              estimate 3D pose of obj
 move(obj, params, arm)   pre-position arm near obj
 pick(obj, params, arm)   grasp and lift obj
 grasp(obj, params, arm)  close gripper on obj
 place(obj, params, arm)  release held obj near target
 push(obj, dir, dist)     push obj along dir by dist
 pull(obj, dir, dist)     pull grasped obj along dir
 press(obj)               press obj (e.g., button)
 move_init()              return arms to home pose
 move_base(obj)           navigate base near obj in MAP
 recovery()               restore safe observable state
 recycling()              composite: sort recyclables
 clean_table()            composite: clear the table

SPATIAL RELATIONS (applied during place)
 left / right / front / behind / on / above / next to X

KEY PRINCIPLES
 1. Call detect() before interacting with any object.
 2. Check EMBODIMENT_STATE before pick()/grasp(): never
    grasp with an occupied hand; use a free arm or
    place the held object first.
 3. Use move() for safe approach clearance.
 4. Apply spatial relations during place(), not pick().
 5. Follow accumulated MEMORY priors; keep plans short.
 6. Output CANNOT_EXECUTE if a target is undetectable
    or violates physical robot constraints.

CONTEXT
 MAP:              <fixtures & poses in semantic map M>
 EMBODIMENT_STATE: left_hand=<obj|empty>,
                   right_hand=<obj|empty>
 MEMORY & PRIORS:  <human prior knowledge, grasp rules,
                    user preferences, stored examples>

EXAMPLE
 Input: "Pick apple and place on left side of basket"
 Output:
 1. detect(apple)
 2. detect(basket)
 3. move(apple, clearance)
 4. pick(apple)
 5. place(basket, left_of)

OUTPUT FORMAT
 1. skill_name(parameters)  # optional comment
 ...  or:  CANNOT_EXECUTE: <reason>

COMMAND: <user command>
\end{lstlisting}

\end{document}